# Preparing for Humanoid Robot Integration in Construction Sites: Autonomy, Operational Integration, and Safety Management

Sihoo Yoon, Ph.D.[1]; Kanghyeok Yang, Ph.D. [2]; Changbum Ryan Ahn, Ph.D. [3]; and Namgyun Kim, Ph.D. [4,*]

[1]Postdoctoral Research Associate, Dept. of Construction Science, Texas A&M University, College Station, TX 77843. Email: shyoon@tamu.edu

[2]Associate Professor, School of Architecture, Chonnam National University, Gwangju 61186, Republic of Korea. Email: kyang@jnu.ac.kr

[3]Professor, Department of Architecture and Architectural Engineering, Seoul National University, Seoul 08826, Republic of Korea. Email: cbahn@snu.ac.kr

[4]Assistant Professor, Dept. of Construction Science, Texas A&M University, College Station, TX 77843. Email: nkim@tamu.edu

*Corresponding Author

## Abstract

Rapid advances in physical artificial intelligence (AI) and humanoid robotics are opening new possibilities for construction automation. Their integration into construction sites raises fundamental questions about industry preparedness, required robotic capabilities, and appropriate levels of autonomy in dynamic and safety-critical environments. While previous studies have examined construction robot adoption and technical capabilities, limited practitioner-based evidence is available on how expectations regarding humanoid robots translate into site management arrangements. To address this gap, this study examined construction practitioners’ perspectives on humanoid robot autonomy, operational integration, and safety management. A literature review identified six management dimensions that informed questionnaire development and a two-round expert review. The survey yielded 56 valid responses from construction practitioners responding from the United States, South Korea, Canada, and Panama. Item-level descriptive analyses, respondent-level cross-tabulations, and exploratory subgroup analyses examined practitioner expectations and management preferences. The findings revealed that practitioners valued task flexibility while favoring clearly defined boundaries on autonomous decision-making. Practitioners distinguished stakeholder responsibilities for task assignment, coordination, emergency intervention, and restart authorization. They also emphasized workforce training, supporting infrastructure, and work-planning adjustments while generally favoring robots that adapt to existing construction processes. These findings were synthesized into six integrated management principles and a conceptual framework, whose application was illustrated through a hypothetical material handling and on-site transportation scenario. This study provides practitioner-based insights into how the construction industry and its jobsites need to evolve, what capabilities humanoid robots should possess, and how their autonomy, authority, and operations should be governed. The proposed framework integrates these considerations into task-specific operating arrangements to support the effective and safe integration of humanoid robots into construction practice.

## Practical Applications

Introducing humanoid robots into construction sites requires preparation beyond selecting robots capable of performing construction tasks. The findings of this study and the proposed framework can help project stakeholders identify the management decisions and site preparations needed before deployment. Project owners can consider robot-related performance expectations, resource requirements, and responsibilities during project planning. General contractors can establish site-wide coordination procedures and shared operating rules, while subcontractors can define assigned robotic tasks, permitted autonomous actions, and supervision requirements. Safety managers can use the framework to identify protective measures, emergency procedures, and conditions for safely restarting robotic operations. Workers can contribute feedback on operational conflicts and emerging hazards. The findings also provide robot developers with insights into capabilities valued by construction practitioners, including task versatility, environmental adaptability, productivity, and adjustable autonomy. By incorporating these considerations into existing work planning, safety briefings, and coordination meetings, project teams can use the framework to establish and reassess operating arrangements as construction activities, robot capabilities, and site conditions change.

# 1. Introduction

The construction industry continues to face labor shortages and challenges in improving productivity while maintaining worker safety. Robotic automation has been investigated to reduce reliance on manual labor for physically demanding or hazardous operations (Bock 2015; Parascho 2023). Robotic systems have been developed for various construction activities, ranging from material handling to inspection (Brosque and Fischer 2022; Linner et al. 2020). Unlike structured manufacturing environments, construction sites continuously change as projects progress, making it difficult to maintain operating conditions optimized for robotic systems (Davila Delgado et al. 2019; Pan and Pan 2020a). Effective deployment therefore requires integrating robotic operations into construction planning and site management.

Most existing construction robots are designed for specific tasks, such as masonry, painting, drywall finishing (e.g., Canvas), and drilling overhead holes for ceiling hangers and brackets (e.g., Hilti Jaibot), and typically require structured, obstacle-free workspaces for operation (Brosque and Fischer 2022; Hu et al. 2021). In contrast, humanoid robots offer a potential alternative, as their human-like configurations enable them to navigate complex construction environments and perform a wider range of tasks without extensive modifications to existing site conditions (Tong et al. 2024; Uthai et al. 2026). Physical artificial intelligence (Physical AI) connects AI-based perception and decision-making with physical action (Xiang et al. 2026). Combined with advances in robotic control, these developments may enable more adaptable and autonomous task execution (Li et al. 2026b; Liu and Liu 2026). Nevertheless, task versatility does not necessarily imply superior productivity across construction activities. Deployment planning must therefore consider where practitioners expect humanoid robots to provide operational value.

Beyond task suitability, autonomous humanoid robots raise questions about how much discretion they should have when performing assigned work. For example, adjusting a travel route may have different operational consequences from modifying an assigned task sequence. Project teams may therefore need to establish action-specific autonomy boundaries and determine when human approval or intervention is necessary (Cheng et al. 2024; Shayesteh and Jebelli 2023; Wang et al. 2025). These boundaries are particularly relevant when robotic decisions could affect other construction activities or established safety controls.

Construction projects involve multiple contractors performing interdependent activities in shared workspaces. Humanoid robot deployment may introduce additional coordination challenges as robots operate alongside existing site activities (Hong and Teizer 2025; Zhang et al. 2023). This requires distinguishing responsibility for daily robot operations from authority over site-wide coordination. Emergency situations also require clear distinctions between intervention authority and permission to resume operations. Furthermore, existing management processes must accommodate the workforce and site resources needed to support robotic operations (Li et al. 2026a; Olukanni et al. 2025). Integrating humanoid robots therefore requires management arrangements that extend beyond individual task automation.

Previous research has examined construction robot adoption and stakeholder perceptions (Vora et al. 2024). Other studies have investigated the technical capabilities and task performance of humanoid robots (Hossain et al. 2026; Liu and Liu 2026; Uthai et al. 2026). However, limited practitioner-based evidence is available on which robotic capabilities and operational functions are valued in construction practice and how these expectations translate into site management arrangements. In particular, the relationship between robot autonomy and human authority in shared workspaces remains insufficiently understood. How these arrangements should be supported by site preparation and safety controls also requires further investigation. Addressing these gaps is important for aligning humanoid robot development with the organizational and operational requirements of construction projects.

To address this gap, this study investigates construction practitioners' expectations regarding humanoid robot deployment at a hypothetical construction site approximately 5–10 years in the future. The scenario assumes that humanoid robots independently perform assigned tasks alongside human workers without directly collaborating on the same task. A structured questionnaire examines practitioners' expectations for humanoid robots and the management arrangements considered necessary for their deployment. The study addresses the following research questions:

- **RQ1.** What roles, benefits, and operational capabilities are expected of humanoid robots on future construction sites?
- **RQ2.** What autonomy boundaries and management requirements are necessary for the effective and safe integration of humanoid robots into construction operations?
- **RQ3.** How can the identified expectations and management requirements inform the development of a framework for managing humanoid robots on construction sites?

This study contributes to construction management research in three ways. First, it identifies practitioner expectations regarding the changes in workforce preparation, supporting infrastructure, work planning, and safety management needed to accommodate humanoid robot deployment. Second, it provides a management-oriented perspective on humanoid robot development by identifying the capabilities and operational functions valued by construction practitioners. Third, it identifies preferred arrangements for governing robot autonomy, stakeholder authority, and operational responsibilities within dynamic and multi-organizational construction environments. These contributions are integrated into a conceptual framework that translates practitioner expectations into task-specific operating arrangements to support the effective and safe integration of humanoid robots into construction practice.

## 2. Background

### *2.1 Robotic Automation in Construction*

Robotic automation has been investigated to address persistent challenges in construction productivity, labor availability, and worker safety (Bock 2015). Construction robotics has progressed from task-specific automation toward systems with greater autonomy and human interaction (Parascho 2023). Nevertheless, many construction robots remain designed for specialized operations (Linner et al. 2020). Commercially introduced construction robots include Canvas for drywall finishing, Hilti Jaibot for overhead drilling, and SAM100 for bricklaying (Brosque and Fischer 2022; Franzè et al. 2025). Studies of robotic rebar tying (Tan et al. 2024) and autonomous on-site construction (Melenbrink et al. 2020) illustrate advances in construction automation. Under suitable operating conditions, these systems have demonstrated benefits for project performance and worker safety (Brosque and Fischer 2022).

In manufacturing and logistics, robotic automation has been integrated into industrial operations, as exemplified by robotic assembly in automotive manufacturing at BMW and Audi and robotic order picking in Amazon fulfillment centers (Allgor et al. 2023; Michalos et al. 2018). These industries often provide relatively structured operating environments where workspaces and processes can be configured to accommodate robotic systems. Construction sites present a different operating context. As projects progress, changing site layouts and concurrent activities make it difficult to establish and maintain robot-optimized workspaces (Davila Delgado et al. 2019; Pradhananga et al. 2021; Zeng et al. 2024). Even technically feasible systems must justify their deployment costs against expected operational benefits (Hu et al. 2021). Studies of robot-oriented construction processes (Vidovszky 2024) and unsuccessful on-site robot adoption (Kim et al. 2026) further emphasize the importance of implementation conditions. Robot integration therefore requires considering how robotic systems can accommodate construction operations and what site adaptations are necessary to support their deployment (Pan and Pan 2020a).

These challenges have increased interest in more adaptable robotic platforms, including humanoid robots designed to operate in environments intended for human workers (Sheng et al. 2025). However, their application across construction activities remains constrained by technical and operational limitations (Uthai et al. 2026). Research on human–robot construction teams further emphasizes the need to coordinate robotic activities with broader construction processes (Atanasova et al. 2025). Together, these studies highlight the importance of considering how robotic capabilities can be integrated into construction operations.

### *2.2 Humanoid Robots in Construction*

Humanoid robots have attracted interest in construction because their human-like configurations are suited to environments originally designed for workers (Tong et al. 2024). Their mobility and manipulation capabilities provide a basis for performing different types of construction work rather than being restricted to a single specialized operation. However, adapting these capabilities to changing construction environments remains technically challenging (Dulanto et al. 2026). Task versatility also does not necessarily imply superior productivity or suitability across construction activities.

Recent studies have investigated the capabilities needed for humanoid robot applications in construction. Hossain et al. (2026) examined humanoid locomotion for material handling and transportation, while Liu and Liu (2026) developed a system for learning construction-related movements from human demonstrations. Related research by Liang et al. (2020) investigated demonstration-based learning for quasi-repetitive tasks under varying workspace conditions. Wonsick et al. (2021) examined human-supervised humanoid operations in hazardous environments, highlighting the role of human oversight during robotic operations. Together, these studies demonstrate progress toward more adaptable task execution under specific operating conditions.

Technical advances alone do not determine where humanoid robots can provide value in construction. Their suitability must be assessed in relation to the intended work, expected contributions relative to task-specific systems, and conditions required for deployment. Existing research offers limited insight into how construction practitioners evaluate these considerations. Examining practitioner expectations therefore provides a basis for identifying appropriate humanoid robot roles and establishing corresponding management arrangements.

### *2.3 Management Requirements for Humanoid Robot Deployment in Construction*

Integrating humanoid robots into construction requires management arrangements that extend beyond technical feasibility. Previous research has examined barriers to construction robot adoption and strategies for overcoming implementation challenges (Pan and Pan 2020a; Tafazzoli et al. 2024; Waqar et al. 2024). Li et al. (2026a) further proposed a planning schema linking robot characteristics, construction activities, operating requirements, and safety considerations. Together, these studies establish the need to consider deployment decisions within existing project management processes. Building on these considerations, the following six management dimensions were identified to address the integration of humanoid robots into construction operations.

*(1) Expected roles and deployment value*: This dimension concerns potential applications of humanoid robots in construction and the operational benefits expected from their deployment relative to task-specific robotic systems. Previous research has evaluated the deployment value of construction robots in terms of safety, quality, schedule, and cost (Brosque and Fischer 2022). Recent studies on humanoid robotics have highlighted their potential mobility, manipulation capabilities, and adaptability to diverse operating environments (Sheng et al. 2025; Uthai et al. 2026). Research on construction robot task planning has also examined how activity requirements and operational constraints influence task execution (Wang et al. 2025). However, greater task versatility does not necessarily translate into greater operational benefits across all construction activities. Defining intended roles and expected deployment value is therefore essential for identifying appropriate applications and establishing the objectives of humanoid robot deployment.

*(2) Autonomy and decision-making boundaries*: This dimension concerns the actions humanoid robots are permitted to perform independently and the conditions requiring human approval or performance validation. Different autonomous actions can have different operational implications. For example, adjusting a travel route within an approved area has different implications from modifying an assigned task sequence. Previous studies have examined the effects of robot autonomy on workers' cognitive demands (Shayesteh and Jebelli 2023) and the alignment of robotic behavior with human safety preferences (Tian and Zou 2025). Defining action-specific autonomy boundaries is therefore essential for enabling operational flexibility while maintaining managerial control over decisions that affect construction operations and safety.

*(3) Operational authority and information access*: This dimension concerns the allocation of operational control, decision-making authority, and access to robot-generated information among project participants. Responsibility for routine robot operations must be distinguished from authority to intervene during emergencies or authorize a restart. Winfield et al. (2021) emphasized the importance of accountability through operational records and investigation procedures. Information generated through digital systems can support construction management (Jiang et al. 2024), although connected robotic systems introduce information-security concerns (Verma et al. 2025). Given the involvement of multiple organizations in construction projects, clearly defining operational authority and corresponding information access is essential for maintaining accountability and avoiding conflicts over robot operations.

*(4) Work-zone and multi-robot coordination*: This dimension concerns the management of shared workspaces and operational interactions among robots, workers, and concurrent construction activities. Ye et al. (2024) developed a two-stage task allocation method for multiple construction robots using an improved genetic algorithm. Liu et al. (2025) reviewed construction human–robot collaboration research covering robot design, perception and interaction, and task allocation and execution. Previous research has also examined human–robot interaction during construction activities (Zhang et al. 2023) and the use of site monitoring to identify potential operational conflicts (Hong and Teizer 2025). Even when humanoid robots perform tasks independently, their movements and activities can interfere with other site operations. Establishing work-zone and multi-robot coordination arrangements is therefore essential for managing spatial and operational conflicts across project participants rather than relying solely on individual robot control.

*(5) Deployment readiness and work planning*: This dimension encompasses the preparation of workforce capabilities, site resources, and construction processes required to support robotic operations. Previous studies have investigated workforce competencies for construction robotics (Olukanni et al. 2025), practitioner attitudes toward collaborative robots (Sam and Franz 2025), factors influencing workers’ acceptance of robotic assistants (Park et al. 2023), and trust in AI-powered robotic systems (Emaminejad et al. 2024). Research on robot-oriented construction processes and on-site robot operation planning has also emphasized the importance of aligning site conditions and work processes with robotic requirements (Li et al. 2026a; Vidovszky 2024). Assessing deployment readiness and corresponding work planning requirements is therefore essential for determining whether technically capable humanoid robots can be accommodated within existing construction operations and what preparations are necessary to support their deployment.

*(6) Safety governance and risk controls*: This dimension concerns the technical safeguards, organizational procedures, and site-specific controls required to manage risks arising from robotic operations. Previous studies have identified emerging safety concerns in construction robotics (Earnest et al. 2026), while an analysis of Occupational Safety and Health Administration’s Severe Injury Reports documented robot-related accidents and injuries in workplaces (Sanders et al. 2024). Previous studies have also investigated physical contact hazards in construction robotics (Cheng et al. 2024) and safe motion planning in confined human–robot workspaces (Dsouza et al. 2025). Giallanza et al. (2024) further emphasized that effective robotic safety depends on integrating technical safeguards with organizational procedures. Given the dynamic and safety-critical nature of construction environments, establishing site-specific risk controls and procedures for responding to hazardous situations is essential for safe humanoid robot deployment.

These management considerations are closely connected. Pan and Pan (2020b) examined construction robot applications through a dialectical system framework connecting technical systems with stakeholders and contextual conditions. Yang et al. (2024) similarly proposed an integrated framework for human–robot collaboration in timber prefabrication. These studies demonstrate the value of examining robotic applications in relation to their organizational and operating contexts. For independently operating humanoid robots, intended roles establish the scope of work, while autonomy boundaries determine how that work can be performed. Corresponding authority and site arrangements are needed to support these permissions. Conversely, limitations in operating conditions can require adjustments to the assigned role or permitted actions.

Although previous studies have addressed important aspects of construction robotics, practitioner-based evidence remains limited on how expectations for independently operating humanoid robots can inform integrated site management arrangements. Table 1 summarizes the six management dimensions, their key management considerations, and representative studies supporting their establishment. These dimensions provide complementary perspectives on deployment rather than independent sets of requirements. Related findings are subsequently examined across dimensions to identify how expected robot contributions can be aligned with operating permissions and supporting site conditions. This interpretive synthesis provides a basis for developing integrated management principles by examining the complementary relationships among the six dimensions.

Table 1. Key Management Dimensions for Humanoid Robot Integration in Construction

| Management Dimension | Key Management Considerations | Supporting Literature |
| --- | --- | --- |
| D1. Expected Roles and Deployment Value | Appropriate construction applications and expected contributions of humanoid robots relative to task-specific systems. | Brosque and Fischer 2022; Sheng et al. 2025; Uthai et al. 2026; Wang et al. 2025 |
| D2. Autonomy and Decision-Making Boundaries | Permissions for independent robot actions and conditions requiring human approval or performance validation. | Shayesteh and Jebelli 2023; Tian and Zou 2025 |
| D3. Operational Authority and Information Access | Allocation of operational control and information access among project participants, including emergency intervention and restart authorization. | Jiang et al. 2024; Verma et al. 2025; Winfield et al. 2021 |
| D4. Work-Zone and Multi-Robot Coordination | Management of shared workspaces and operational conflicts involving robots and other site activities. | Hong and Teizer 2025; Liu et al. 2025; Ye et al. 2024; Zhang et al. 2023 |
| D5. Deployment Readiness and Work Planning | Preparation of workforce capabilities, site resources, and work processes to support robotic operations. | Emaminejad et al. 2024; Li et al. 2026a; Olukanni et al. 2025; Sam and Franz 2025; Vidovszky 2024 |
| D6. Safety Governance and Risk Controls | Site-specific protective controls and procedures for maintaining safe robotic operations. | Cheng et al. 2024; Dsouza et al. 2025; Earnest et al. 2026; Giallanza et al. 2024; Sanders et al. 2024 |

## 3. Research Process

This study followed five steps: (1) identifying management dimensions through a literature review; (2) developing and refining a structured questionnaire through a two-round expert review; (3) collecting survey responses from construction industry professionals; (4) analyzing responses using item-level descriptive statistics, respondent-level cross-tabulations, and exploratory subgroup analyses; and (5) synthesizing the findings into a conceptual site management framework. The following sections describe each step in detail.

### *3.1 Identification of Management Dimensions*

The six management dimensions identified through the literature review in Section 2.3 (Table 1) provided a structured basis for questionnaire development. These dimensions were used to organize management considerations into survey items, guide the analysis of practitioner responses, and support the subsequent synthesis of findings into a conceptual framework for humanoid robot integration in construction.

### *3.2 Questionnaire Design and Two-Round Expert Review*

Based on the six management dimensions identified in Section 3.1, a structured questionnaire was developed using five-point rating scales, multiple-choice questions, and scenario-based questions. Respondents were asked to consider a hypothetical construction site approximately 5–10 years in the future, where humanoid robots independently perform assigned tasks while human workers conduct separate activities. Illustrations and a short video were provided to clarify the assumed robot capabilities and operational scenarios.

A two-round expert review was conducted with the same eight construction industry professionals to evaluate the appropriateness of the questionnaire. The reviewers represented owner/client organizations (50.0%) and general contractor/construction management firms (50.0%), including project managers (37.5%), planning and project controls professionals (25.0%), project/field engineers (25.0%), and executives/company owners (12.5%). Most had 11–20 years of construction experience (75.0%), while 87.5% reported basic knowledge of construction robots and 62.5% reported basic familiarity with humanoid robots.

In the first round, experts evaluated individual questions or question groups using a five-point appropriateness scale (1 = Very inappropriate; 5 = Very appropriate), considering their relevance, clarity, comprehensibility, and applicability. The mean appropriateness score was 4.23, with 90.4% of ratings indicating appropriate or very appropriate. Major revisions included clarifying the deployment assumptions, adding a minimum productivity requirement relative to human workers, reformulating autonomy-related questions from importance ratings to directional assessments of autonomy adjustment, and replacing hypothetical accident risk assessments with specific safety management requirements.

In the second round, the same experts evaluated seven selected elements concerning operational control authority, site-wide emergency shutdown, data access, deployment strategy, site-specific sensor and perception testing, onboard physical emergency-stop mechanisms, and battery and electrical fire prevention. The mean appropriateness score was 4.52, with 92.9% of ratings indicating appropriate or very appropriate. The final questionnaire comprised 77 items organized into the six management dimensions. The complete instrument, including question wording and response options, is provided in Protocol S1 (Supplemental Materials).

### *3.3 Data Collection*

The finalized English-language questionnaire was administered using Qualtrics. Participants were recruited through targeted distribution to construction practitioners via Texas A&M University’s Construction Industry Advisory Council network and industry contacts reached through academic networks. Distribution was directed to practicing construction professionals with experience in construction operations, project management, engineering, planning, or safety management. This recruitment approach constituted nonprobability sampling through professional networks. The eight professionals who participated in the questionnaire’s expert review did not participate in the main survey.

The study was approved by the Texas A&M University Institutional Review Board (IRB No. 2026-1028). Electronic informed consent was obtained from all participants before they began the questionnaire. Data were collected between August and November 2026. Qualtrics recorded 83 survey responses, of which 27 were discontinued before completion and excluded from analysis. The remaining 56 responses were retained after reviewing completeness across the 77 research items, allowing appropriate skips arising from conditional survey branching. The final sample included practitioners from the United States, South Korea, Canada, and Panama. Respondents’ professional backgrounds and experience were summarized to characterize the sample.

The study adopted an exploratory approach to examining practitioner expectations under the hypothetical deployment scenario described in Section 3.2. Given the nonprobability recruitment approach and the emerging nature of humanoid robot deployment, the findings were interpreted as perspectives of the participating practitioners rather than population-wide estimates or evidence of actual robot performance.

### *3.4 Data Analysis*

The survey responses were analyzed to examine practitioners’ expectations and management priorities regarding humanoid robot deployment. The analysis covered 77 research items organized according to the six management dimensions. These dimensions served as thematic categories for presenting the results rather than as composite measurement scales. Accordingly, responses were analyzed at the item level without calculating aggregate dimension scores.

Frequencies and percentages were used to summarize respondent characteristics and responses to binary, single-choice, and multiple-response questions. For multiple-response questions concerning operational authority and information access, the percentage selecting each stakeholder category was calculated using the number of respondents who answered the corresponding item as the denominator. Consequently, the sum of percentages across stakeholder categories could exceed 100%. The conditional item on integrated robot registration and management was analyzed using the 55 eligible respondents who answered it. Minimum productivity requirements were reported as distributions across the original response intervals.

Five-point rating items were summarized using response distributions and, where applicable, mean scores and standard deviations (SDs). Medians and interquartile ranges were additionally reported for anticipated deployment barriers, work-planning requirements, and safety-related rating items. Comparisons between task-specialized robots and general-purpose humanoid robots were summarized using response-category proportions. Mean-based rankings were restricted to item sets sharing the same response scale and evaluative purpose, such as expected benefits, work suitability, and operational barriers. These rankings described relative ratings within the sample and were not interpreted as evidence of statistically significant differences. Where applicable, the proportions selecting the two highest response categories were reported and interpreted according to the corresponding scale, distinguishing agreement, importance, expected benefits, suitability, and perceived operational barriers.

Items assessing the direction of autonomy adjustment were summarized as preferences for reduced, unchanged, or increased autonomy. Responses concerning rework allocation were summarized as preferences for rework by a human worker, rework by the humanoid robot, or either option.

Respondent-level cross-tabulations were conducted for selected pairs of survey items identified through the interpretive synthesis described in Section 3.5. The analysis examined whether complementary or contrasting management preferences coexisted within individual respondents. Responses were categorized according to the relevant management preferences, with the two highest rating categories combined where applicable. For multiple-response items, responses were coded according to whether the corresponding stakeholder category was selected. Conditional response proportions were calculated using the number of respondents expressing the reference preference as the denominator. Detailed cross-tabulation results are provided in Table S2.

Exploratory subgroup analyses examined similarities and variations in management preferences by response location and professional role. Comparisons by response location were restricted to the United States and South Korea because Canada and Panama each had only one respondent. Professional roles were grouped into project/construction managers, executives/company owners, and other professionals. Fisher’s exact tests, Mann–Whitney U tests, Kruskal–Wallis tests, and permutation-based chi-square tests were applied according to the response format and group structure. The Benjamini–Hochberg procedure was applied separately to the 130 comparisons for each grouping factor. Tables S3 and S4 present the same selected comparisons relevant to the proposed management principles, with adjusted p-values based on the full set of comparisons. Subgroup composition is summarized in Table S5. Given the nonprobability sampling approach and limited subgroup sizes, these analyses were interpreted as exploratory.

### *3.5 Conceptual Framework Development*

A conceptual site management framework was developed through an interpretive synthesis of the survey findings in relation to the management considerations identified in the literature review. The six management dimensions guided the examination of practitioner expectations and preferences. Findings from different dimensions were considered together when they informed a common deployment decision, such as defining assigned work, specifying autonomous permissions, allocating authority, or establishing supporting operating conditions.

The synthesis examined complementary and contrasting response patterns. Complementary findings informed connections between an intended operation and the responsibilities or site conditions needed to support it. Contrasting patterns informed distinctions between related decisions, such as expected task versatility and permission to modify assigned task sequences, or emergency-stop authority and restart authorization. Selected survey items identified through this initial synthesis were subsequently examined using respondent-level cross-tabulations to determine whether the corresponding management preferences coexisted within individual respondents. These analyses provided additional descriptive evidence for interpreting the identified patterns rather than establishing statistical associations or causal relationships. Findings with divided preferences were retained as matters requiring project-specific consideration rather than converted into uniform management requirements.

The resulting interpretations were synthesized into six management principles based on the supporting survey findings and their operational implications. These principles informed three interconnected framework components according to their decision-making functions: *Intended Roles and Deployment Expectations* addresses assigned work and anticipated contributions; *Autonomy Boundaries and Decision Authority* addresses permitted actions, approvals, and stakeholder authority; and *Site Preparation and Operating Requirements* addresses the resources, organizational arrangements, and protective controls supporting deployment. The components organize the application of the principles rather than represent a one-to-one regrouping of the six survey dimensions. Individual principles may connect more than one component.

The components jointly inform task-specific operating arrangements and incorporate feedback and reassessment as site conditions and operational evidence change. Survey findings directly informed selected authority distinctions, while additional stakeholder responsibilities were proposed by interpreting these findings alongside the operational functions discussed in the literature. The framework’s application was illustrated through a hypothetical scenario involving material handling and on-site transportation.

# 4. Results

## *4.1 Respondent Characteristics*

A total of 56 valid responses were included in the analysis. Detailed demographic and professional characteristics of the respondents are provided in Table S1. Based on Internet Protocol (IP) address-derived response location data, responses were received from the United States (64.3%), South Korea (32.1%), Canada (1.8%), and Panama (1.8%). Most respondents worked for general contractor/construction management firms (57.1%), followed by owner/client organizations (23.2%). The respondents represented diverse professional roles, with project/construction managers (30.4%) and executives/company owners (25.0%) comprising the largest groups. Their average age was 43.6 years (SD = 10.8), ranging from 24 to 79 years. Most respondents (75.0%) had more than 10 years of construction industry experience. Regarding construction sectors, commercial construction (44.6%) and residential construction (37.5%) were the most frequently represented, with some respondents reporting involvement in multiple sectors.

The respondents generally had limited professional experience with construction robots. Although 41.1% reported basic knowledge of construction robots, only 5.4% had indirect or direct professional experience with their application. Similarly, most respondents reported limited familiarity (44.6%) or basic familiarity (41.1%) with humanoid robots, while 8.9% indicated good familiarity.

## *4.2 Expected Roles and Deployment Value*

Fig. 1 compares task-specialized robots (Type A) with general-purpose humanoid robots (Type B). Humanoid robots were favored for task flexibility (76.8%), and half of respondents (50.0%) considered them more adaptable to construction site conditions, whereas task-specialized robots were favored for productivity (73.2%), safety and reliability (48.2%), and cost efficiency (44.6%). Practitioners therefore anticipated the comparative value of humanoid robots primarily in task flexibility.

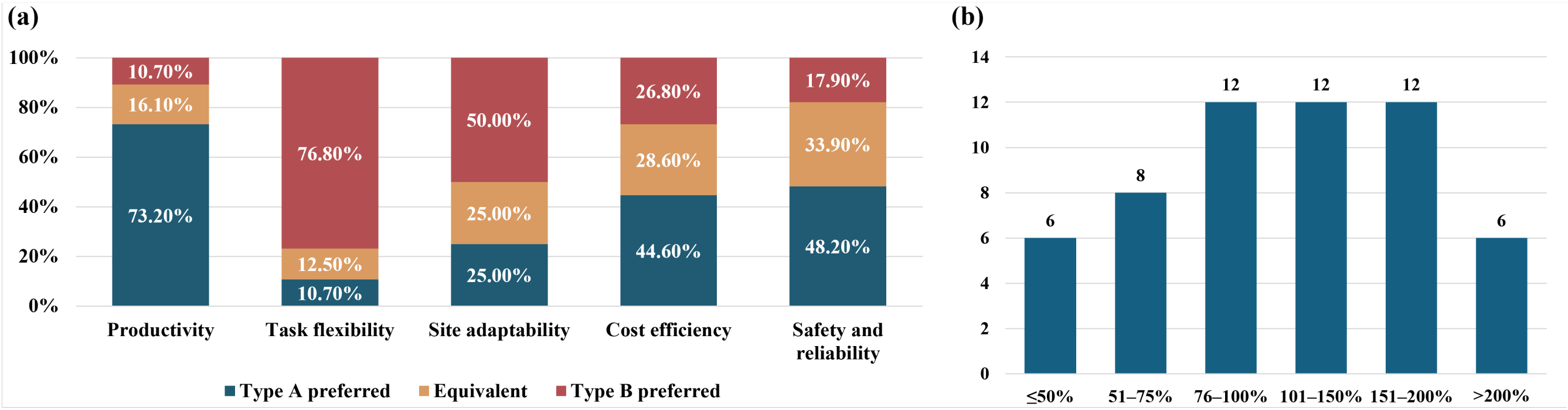

Fig. 1 Practitioners’ expectations regarding humanoid robot deployment: (a) comparative assessments of task-specialized robots (Type A) and general-purpose humanoid robots (Type B) across five performance criteria; and (b) minimum productivity required for humanoid robot deployment relative to an average human worker performing the same task

Regarding minimum productivity, 53.6% of respondents would consider deployment only if humanoid robots exceeded 100% of the productivity of an average human worker, whereas 46.4% were willing to consider deployment at 100% or less. Table 2 summarizes expected benefits and work suitability. Higher productivity through continuous operation and improved worker safety and reduced physical demand received the highest benefit ratings (both $M = 3.91$), whereas work quality and accuracy received the lowest ($M = 3.27$). Repetitive tasks were rated most suitable ($M = 4.30$), followed by work in harsh environments, physically demanding activities, and high-risk tasks (all $M \geq 4.09$); monitoring activities received the lowest suitability rating ($M = 3.43$).

Table 2. Expected benefits and work suitability of humanoid robots

| Expected benefits | Mean | High rating, n (%) | Work suitability | Mean | High rating, n (%) |
| --- | --- | --- | --- | --- | --- |
| Productivity through continuous operation | 3.91 | 40 (71.4%) | Repetitive tasks | 4.30 | 48 (85.7%) |
| Worker safety and reduced physical demand | 3.91 | 41 (73.2%) | Harsh environments | 4.16 | 44 (78.6%) |
| Real-time site data | 3.89 | 40 (71.4%) | Physically demanding tasks | 4.09 | 44 (78.6%) |
| Labor shortage mitigation | 3.86 | 39 (69.6%) | High-risk tasks | 4.09 | 42 (75.0%) |
| Faster project completion | 3.61 | 35 (62.5%) | Monitoring activities | 3.43 | 28 (50.0%) |
| Cost reduction | 3.41 | 27 (48.2%) | — | — | — |
| Work quality and accuracy | 3.27 | 27 (48.2%) | — | — | — |

*Note:* High rating indicates selection of the two highest response categories: highly or very highly expected for benefits, and highly or very highly suitable for work suitability. Items are arranged in descending order of mean scores separately for expected benefits and work suitability.

### *4.3 Autonomy and Decision-Making Boundaries*

Table 3 presents preferences regarding permissible autonomous actions and managerial authority. Support was highest for pausing work and issuing safety warnings (91.1%) and lowest for independently modifying assigned task sequences (46.4%), indicating greater reservations about autonomous decisions that could affect planned construction operations. Most respondents (89.3%) supported allowing site managers to adjust robot autonomy according to assigned tasks and prevailing site conditions.

Table 3. Permissible autonomous actions and managerial authority

| Autonomous action / authority | Yes, n (%) | No, n (%) | Autonomous action / authority | Yes, n (%) | No, n (%) |
| --- | --- | --- | --- | --- | --- |
| Travel-path modification | 46 (82.1%) | 10 (17.9%) | Task pause and safety warning | 51 (91.1%) | 5 (8.9%) |
| Task-sequence modification | 26 (46.4%) | 30 (53.6%) | Emergency-response actions | 47 (83.9%) | 9 (16.1%) |
| Autonomous correction or rework | 38 (67.9%) | 18 (32.1%) | Site managers’ authority to adjust autonomy | 50 (89.3%) | 6 (10.7%) |

Table 4 summarizes preferences regarding adjustments to robot autonomy under different conditions. Reducing autonomy was the most frequently preferred direction when tasks involved higher safety risks (48.2%), greater site complexity (44.6%), increased worker proximity (42.9%), and greater task complexity (42.9%), but preferences remained divided and no condition received majority support for reducing autonomy. Successful site-specific performance validation was the only condition under which a majority supported increasing autonomy (57.1%).

Table 4. Practitioners' preferences regarding adjustments to robot autonomy under different conditions

| Adjustment condition | Significantly reduced | Somewhat reduced | Unchanged | Somewhat increased | Significantly increased |
| --- | --- | --- | --- | --- | --- |
| Task complexity | 11 (19.6%) | 13 (23.2%) | 17 (30.4%) | 10 (17.9%) | 5 (8.9%) |
| Site complexity | 9 (16.1%) | 16 (28.6%) | 12 (21.4%) | 15 (26.8%) | 4 (7.1%) |
| Task safety risk | 17 (30.4%) | 10 (17.9%) | 9 (16.1%) | 10 (17.9%) | 10 (17.9%) |
| Proximity to workers | 8 (14.3%) | 16 (28.6%) | 14 (25.0%) | 10 (17.9%) | 8 (14.3%) |
| Task importance | 8 (14.3%) | 10 (17.9%) | 17 (30.4%) | 15 (26.8%) | 6 (10.7%) |
| Site-specific performance validation | 1 (1.8%) | 6 (10.7%) | 17 (30.4%) | 22 (39.3%) | 10 (17.9%) |

*Note*: Values are presented as n (%). Percentages may not sum to 100% because of rounding. Combined percentages reported in the text were calculated from the corresponding response counts.

### *4.4 Operational Authority and Information Access*

Fig. 2(a) presents respondents’ preferences regarding the allocation of operational authority among construction project stakeholders. Subcontractors were most frequently selected for routine start/stop operations (82.1%) and task assignment or modification (83.9%). Emergency-stop authority received broad support across stakeholder groups, particularly safety managers (83.9%) and nearby workers (76.8%). However, preferences differed considerably for restarting robots after an emergency stop. Safety managers received the highest support for restart authority (75.0%), followed by general contractors (62.5%), whereas only 7.1% supported granting this authority to nearby workers. These findings indicate that respondents favored broad accessibility to emergency stopping while preferring more restricted authority for restarting robotic operations.

Fig. 2(b) illustrates respondents’ preferences regarding access to robot-generated information. General contractors received support from at least 71.4% of respondents across all seven data categories, including site video and images (94.6%) and productivity and progress information (94.6%). General contractors and subcontractors received equal support for access to activity and task records (both 89.3%). Access preferences also varied according to stakeholder roles. Safety managers received the highest support for access to incident and near-miss records (92.9%), while robot providers received the highest support for access to maintenance and software records (91.1%). Workers were selected less frequently across all data categories, with percentages ranging from 12.5% to 30.4%. These findings suggest that respondents favored differentiated access to robot-generated information based on stakeholder responsibilities.

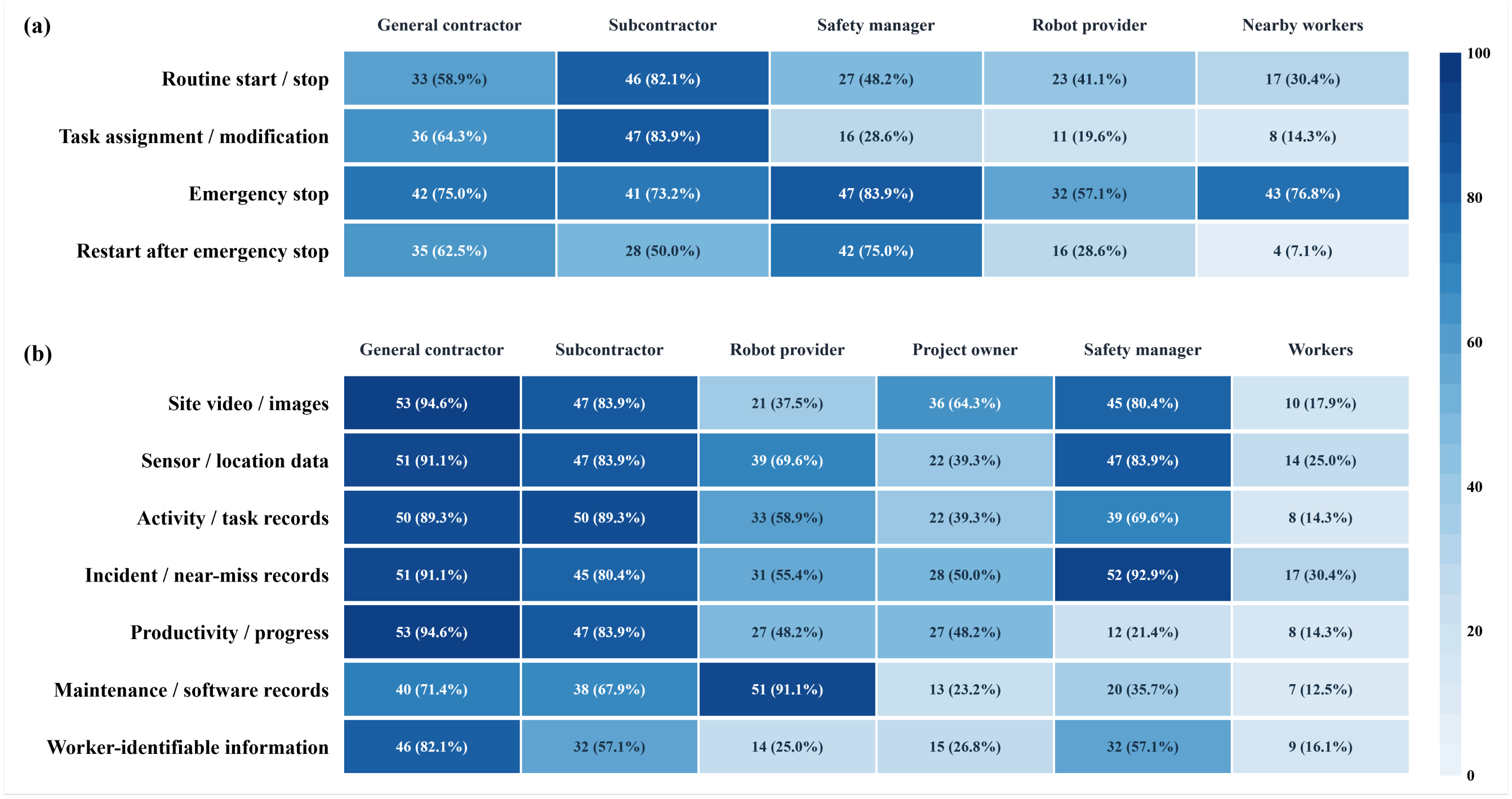

Fig. 2 Operational authority and information access: (a) authority to control humanoid robot operations; and (b) access to robot-generated data. Values indicate n (%), with multiple responses allowed for each item (N = 56)

Table 5 summarizes respondents’ preferences regarding site-wide robot management and priority control issues. Nearly all respondents (98.2%) supported providing general contractors with access to a site-wide emergency shutdown function, regardless of which organization operated the robots. Among the 55 respondents eligible for the subsequent question, 98.2% also supported an integrated system for registering and managing all humanoid robots operating on the site. Regarding operational control issues requiring clarification before deployment, the priority of conflicting instructions was most frequently selected (39.3%), followed by final operational control (25.0%) and authority to start, pause, or restart robotic operations (21.4%). These results highlight respondents’ emphasis on establishing clear authority structures and resolving potential conflicts among project participants.

Table 5. Site-wide robot management and priority control issues

| Item | Response | n (%) | Response | n (%) |
| --- | --- | --- | --- | --- |
| Site-wide emergency shutdown | Yes | 55 (98.2%) | No | 1 (1.8%) |
| Integrated registration and management* | Yes | 54 (98.2%) | No | 1 (1.8%) |
| Most important control issue | Priority of conflicting instructions | 22 (39.3%) | Final operational control | 14 (25.0%) |
| | Start, pause, and restart authority | 12 (21.4%) | Remote control by robot providers | 3 (5.4%) |
| | Task assignment and modification authority | 3 (5.4%) | Other | 2 (3.6%) |

*Note*: N = 56, except for integrated registration and management (n = 55). *This conditional question was administered to respondents supporting general contractor access to site-wide emergency shutdown.

## *4.5 Work-Zone and Multi-Robot Coordination*

Fig. 3 presents practitioners’ preferences regarding the coordination of overlapping work zones involving workers and humanoid robots, as well as multiple humanoid robots. Regarding worker–robot coordination, prioritizing worker safety over productivity received the highest level of agreement (92.9%), followed by requiring robots to automatically slow down or stop when their operations interfere with workers (91.1%). Respondents expressed more divided views regarding adjustments to work sequences. While 55.4% agreed that humanoid robots could suggest alternative task orders to workers, 64.3% supported requiring managerial or supervisory approval before such suggestions were made. These findings indicate strong support for coordination measures that prioritize safety, alongside less consistent preferences regarding robot-initiated changes to work arrangements.

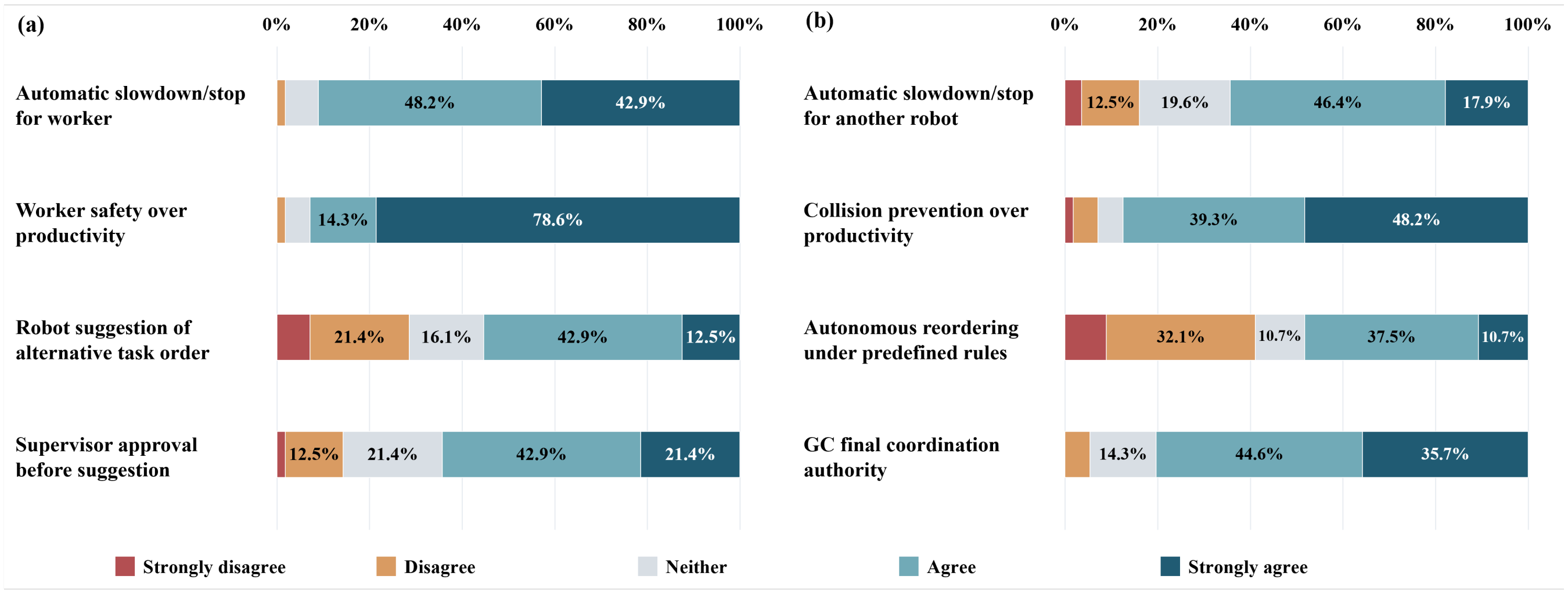

Fig. 3 Coordination preferences for overlapping work zones: (a) Worker-robot coordination; (b) Robot-robot coordination

Regarding robot-robot coordination, 87.5% of respondents agreed that collision prevention and equipment protection should take priority over productivity. Agreement was lower for requiring robots to automatically slow down or stop when interfering with another robot’s operations (64.3%). Allowing robots to change task sequences without human approval when predefined coordination rules could resolve operational conflicts received agreement from 48.2% of respondents. In comparison, 80.4% agreed that general contractors should have final coordination authority when robots managed by different subcontractors experience operational conflicts.

### *4.6 Deployment Readiness and Work Planning*

As shown in Fig. 4(a), 60.7% of respondents preferred humanoid robots capable of operating within existing construction processes and site environments with minimal changes, whereas 39.3% favored redesigning workflows and management systems. For rework (Fig. 4(b)), 60.7% considered either humans or robots acceptable, with 21.4% preferring robots and 17.9% preferring human workers. These findings suggest a preference for integrating humanoid robots into existing environments while retaining flexibility in allocating corrective work.

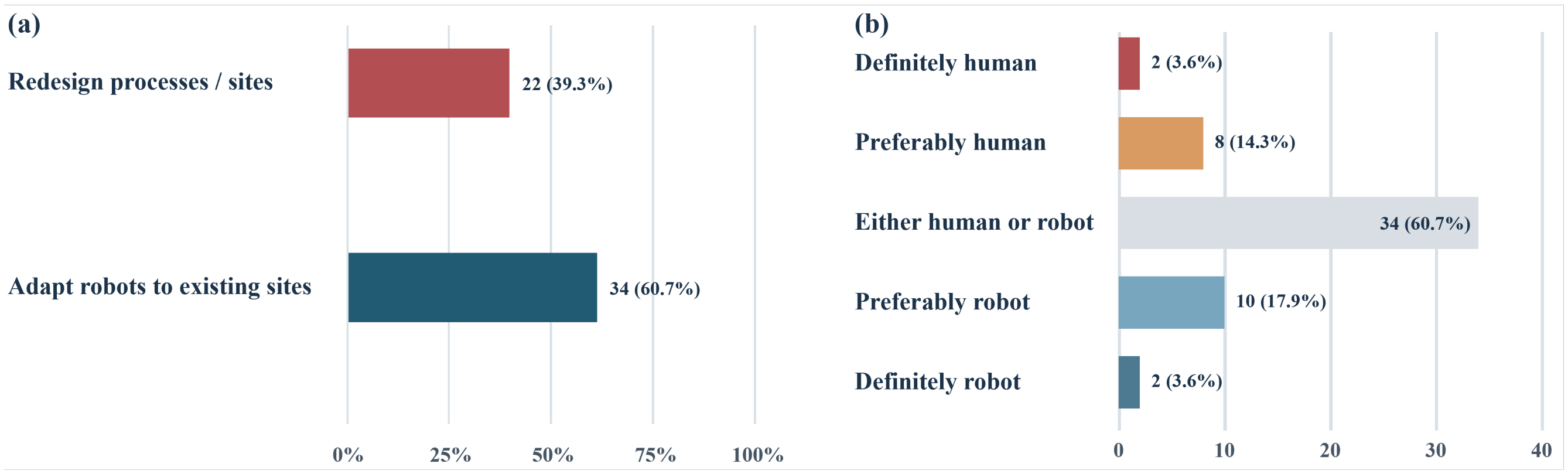

Fig. 4 Deployment readiness and work planning: (a) preferred integration strategy; (b) responsibility for rework

Table 6 summarizes anticipated deployment barriers and work-planning requirements. Communication and network limitations ($M = 3.89$), unreliable hardware and software ($M = 3.86$), and unpredictable movements of workers and equipment ($M = 3.79$) were rated as the most significant barriers, whereas harsh environmental conditions received the lowest rating ($M = 2.38$). Respondents thus perceived communication, system reliability, and coordination challenges as more substantial obstacles than harsh environmental conditions.

Table 6. Anticipated deployment barriers and work planning requirements

| Category | Operational barrier | Mean (SD) | Median (Q1–Q3) | Significant /<br>Very significant, n (%) |
| --- | --- | --- | --- | --- |
| Anticipated operational barriers | Communication and network limitations | 3.89 (1.15) | 4 (3–5) | 38 (67.9%) |
| | Hardware/software unreliability | 3.86 (1.18) | 4 (3–5) | 34 (60.7%) |
| | Unpredictable worker/equipment movements | 3.79 (1.06) | 4 (3–5) | 36 (64.3%) |
| | Shortage of trained managers | 3.59 (1.07) | 4 (3–4) | 32 (57.1%) |
| | Changing work environments | 3.41 (0.89) | 3 (3–4) | 26 (46.4%) |
| | Uneven surfaces and obstacles | 3.23 (1.03) | 3 (3–4) | 24 (42.9%) |
| | Harsh environmental conditions | 2.38 (1.07) | 2 (2–3) | 10 (17.9%) |
| | **Management consideration** | **Mean (SD)** | **Median (Q1–Q3)** | **Agree /<br>Strongly agree, n (%)** |
| Operational preparation and work planning | Training for relevant project participants | 4.66 (0.64) | 5 (4–5) | 53 (94.6%) |
| | Charging/maintenance areas in site layout | 4.38 (0.70) | 4 (4–5) | 51 (91.1%) |
| | Designated on-site human supervision | 4.13 (1.15) | 5 (4–5) | 43 (76.8%) |
| | Charging/maintenance time in schedules | 4.07 (0.95) | 4 (4–5) | 45 (80.4%) |
| | Scheduling based on robot productivity | 3.82 (1.05) | 4 (3–5) | 39 (69.6%) |

*Note*: Operational barriers were evaluated using a five-point barrier scale, while management considerations were evaluated using a five-point agreement scale. Items are arranged in descending order of mean scores within each group. SD = standard deviation; Q1 and Q3 represent the first and third quartiles, respectively.

Respondents strongly supported training for relevant project participants (M = 4.66; 94.6% agreement) and designated charging and maintenance areas within site layouts (91.1%). Scheduling provisions (charging and maintenance time and robot-productivity-based work schedules) and designated human supervision also received substantial support (69.6–80.4%).

### *4.7 Safety Governance and Risk Controls*

Table 7 summarizes perceptions of safety implications and risk control requirements. Respondents were evenly divided on overall site safety: half expected humanoid robots to change the types of safety risks without substantially affecting overall safety, and half anticipated an improvement, while none expected overall safety to worsen. Most respondents (94.6%) supported allowing site safety managers to adjust minimum safe distances between workers and humanoid robots according to task risk and site conditions, within established regulatory, manufacturer, and project safety requirements.

Table 7. Safety perceptions and management requirements for humanoid robots

| Category | Item | Response / Mean (SD) | Median (Q1 -Q3) | High rating, n (%) |
| --- | --- | --- | --- | --- |
| Overall safety perceptions | Overall site safety | Risks change: 28 (50.0%); Improve: 28 (50.0%); Worsen: 0 (0.0%) | — | — |
| | Minimum safe-distance adjustment | Yes: 53 (94.6%); No: 3 (5.4%) | — | — |
| Importance of safety measures | Battery and electrical fire prevention | 4.52 (0.81) | 5 (4–5) | 52 (92.9%) |
| | Onboard physical emergency-stop mechanism | 4.52 (0.76) | 5 (4–5) | 51 (91.1%) |
| | Site-specific sensor and perception testing | 4.43 (0.71) | 5 (4–5) | 51 (91.1%) |
| Agreement with safety management requirements | Fall and dropped-object protection | 4.55 (0.78) | 5 (4–5) | 51 (91.1%) |
| | Robot-specific requirements in safety regulations and plans | 4.55 (0.63) | 5 (4–5) | 52 (92.9%) |
| | Robot-specific emergency procedures | 4.54 (0.71) | 5 (4–5) | 51 (91.1%) |
| | Incident and near-miss recording and investigation | 4.50 (0.76) | 5 (4–5) | 52 (92.9%) |
| | Clear operating-status signals | 4.45 (0.74) | 5 (4–5) | 52 (92.9%) |
| | Daily work planning and safety briefings | 4.36 (0.67) | 4 (4–5) | 52 (92.9%) |

*Note*: SD = standard deviation; Q1 and Q3 = first and third quartiles, respectively. High rating indicates selection of the two highest response categories: very or extremely important for safety measures, and agree or strongly agree for safety management requirements.

All three safety measures and all six safety management requirements received high ratings, with more than 90% of respondents selecting the top two response categories for every item. Mean ratings ranged from 4.36 (daily work planning and safety briefings) to 4.55 (fall and dropped-object protection, and robot-specific requirements in safety regulations and plans), indicating strong support for preventive and emergency safety measures before deploying humanoid robots in construction environments.

## *4.8 Respondent-Level Management Preference Patterns*

Respondent-level cross-tabulations were conducted to examine the coexistence of complementary or contrasting management preferences identified across the six management dimensions. Detailed results are provided in Table S2.

Regarding task versatility and autonomy, 23 of the 43 respondents (53.5%) who favored humanoid robots over task-specialized robots in terms of task flexibility did not support autonomous task-sequence modification. Among the 50 respondents supporting site managers’ authority to adjust robot autonomy, 29 (58.0%) favored increasing autonomy following successful site-specific performance validation. Of the 32 respondents favoring autonomy expansion following such validation, 30 (93.8%) considered site-specific testing of robot sensors and perception systems very or extremely important.

Regarding operational authority and coordination, 39 of the 47 respondents (83.0%) assigning task assignment or modification authority to subcontractors also supported general contractors having final coordination authority over conflicts involving robots managed by different subcontractors. Among the 43 respondents assigning emergency-stop authority to nearby workers, 39 (90.7%) did not assign restart authority to these workers, and 40 (93.0%) supported incorporating robot-specific emergency procedures into site emergency plans.

Regarding deployment readiness, among the 34 respondents favoring humanoid robots capable of adapting to existing construction processes with minimal changes, 31 (91.2%) supported designated charging, docking, and maintenance areas, and 33 (97.1%) supported training for relevant project participants. Furthermore, 34 of the 40 respondents (85.0%) who highly or very highly expected productivity improvements through continuous operation supported incorporating charging and maintenance time into construction schedules.

Regarding safety, all 28 respondents expecting an overall improvement in construction site safety considered onboard physical emergency-stop mechanisms very or extremely important. Among the 41 respondents who highly or very highly expected improved worker safety and reduced physical demand, 40 (97.6%) supported prioritizing worker safety over productivity. These response patterns illustrate how expectations regarding humanoid robot deployment coexist with preferences for corresponding operational arrangements and protective controls.

## *4.9 Management Preferences by Response Location and Professional Role*

Exploratory subgroup analyses examined similarities and variations in management preferences by response location and professional role. Only one response-location comparison remained statistically significant after adjustment for multiple comparisons, while none of the professional role comparisons met the adjusted significance threshold. Selected comparisons relevant to the proposed management principles are presented in Tables S3 and S4.

Several management preferences received broad support among respondents located in both the United States and South Korea. More than 85% of respondents in each group supported site managers’ authority to adjust robot autonomy, prioritizing worker safety over productivity, providing designated charging and maintenance areas, and the importance of onboard physical emergency-stop mechanisms. Greater variation was observed regarding managerial approval before robots suggest changes to workers’ task sequences, with agreement from 94.4% of respondents located in South Korea and 50.0% of those located in the United States (adjusted $p = 0.044$). Expectations regarding overall site safety also varied (83.3% versus 33.3% expecting improvement), although this difference did not remain statistically significant after adjustment (adjusted $p = 0.075$).

Across the three professional role groups, more than 90% of respondents supported prioritizing worker safety over productivity and providing general contractors with site-wide emergency shutdown authority. Descriptive variations were observed in operational authority preferences. For example, subcontractor authority over task assignment and modification was supported by 64.7% of project/construction managers, 100.0% of executives/company owners, and 88.0% of other professionals. Given the limited subgroup sizes and differences in subgroup composition (Table S5), these findings should be interpreted as exploratory response patterns rather than established differences between national construction industries or professional groups.

## 5. Conceptual Framework for Humanoid Robot Integration in Construction

### *5.1 Management Principles Across the Six Dimensions*

Following the synthesis approach described in Section 3.5, item-level findings and respondent-level response patterns were examined according to their operational implications. This interpretive synthesis resulted in six management principles (P1–P6), as summarized in Table 8. These principles connect expected robot contributions, autonomous permissions, stakeholder responsibilities, and supporting site conditions rather than establish statistical or causal relationships between survey items.

Table 8. Cross-Dimensional Management Principles Derived from Practitioner Expectations

| Cross-dimensional evidence | Integrated interpretation | Proposed management principle |
| --- | --- | --- |
| **D1 and D2:** Among respondents favoring humanoid task flexibility, 53.5% did not support autonomous task-sequence modification. | Task versatility and decision autonomy are distinct deployment decisions. | **P1. Separate task versatility from decision autonomy:** Define assigned work separately from permissions to modify work arrangements. |
| **D2 and D6:** Support for autonomous actions varied | Permissions depend on the | **P2. Define action-specific and** |
| (46.4–91.1%). Among respondents favoring autonomy expansion following validation, 93.8% emphasized site-specific sensor and perception testing. | action, operating conditions, and demonstrated capabilities. | **condition-dependent permissions:** Specify permitted actions, approval conditions, and grounds for reassessment. |
| **D3 and D4:** Among respondents assigning task authority to subcontractors, 83.0% supported GC final coordination authority. Information-access preferences varied by stakeholder. | Local operations and site-wide coordination need distinct yet connected responsibilities and information. | **P3. Align operational authority, coordination, and information access:** Define decision rights, escalation authority, and supporting information. |
| **D3 and D6:** Among respondents assigning emergency-stop authority to nearby workers, 90.7% did not assign restart authority to them, and 93.0% supported robot-specific emergency procedures. | Emergency intervention and resumption involve different responsibilities. | **P4. Separate emergency intervention from restart authorization:** Define stopping permissions and restart approval responsibilities. |
| **D1 and D5:** Among respondents expecting continuous-operation productivity benefits, 85.0% supported charging and maintenance time in schedules. Preferences for existing processes coexisted with training and infrastructure requirements. | Expected contributions and site compatibility require deliberate preparation. | **P5. Align deployment expectations with site readiness and work planning:** Specify supporting workforce, infrastructure, and scheduling requirements. |
| **D1, D4, and D6:** Among respondents expecting worker safety benefits, 97.6% prioritized worker safety over productivity. All respondents expecting overall safety improvement emphasized physical emergency stops. | Anticipated safety benefits do not remove the need for protective controls. | **P6. Establish protective controls independently of anticipated safety benefits:** Address task-related and robot-related hazards. |

*Note:* GC = general contractor; D1–D6 = management dimensions; P1–P6 = proposed management principles. Supporting item-level and respondent-level findings are presented in Sections 4.2–4.8 and Table S2.

The six principles connect three sets of management decisions. P1 and P2 distinguish assigned work from autonomous permissions, accounting for the consequences of individual actions, demonstrated capabilities, and operating conditions. P3 and P4 connect robotic autonomy with organizational authority by distinguishing routine operations, site-wide coordination, emergency intervention, and restart authorization. P5 and P6 connect expected deployment benefits with supporting workforce capabilities, infrastructure, work planning, and protective controls. Together, these principles emphasize that permitted robotic actions must remain consistent with available site resources and management arrangements.

Fig. 5 illustrates how the six management dimensions informed the management principles and their integration into three interconnected framework components: *Intended Roles and Deployment Expectations* (C1), *Autonomy Boundaries and Decision Authority* (C2), and *Site Preparation and Operating Requirements* (C3). The principles and their corresponding linkages are visually grouped into three management decision categories: task and autonomy specification (P1–P2), authority and coordination (P3–P4), and site readiness and risk controls (P5–P6). Individual principles inform multiple framework components according to their decision-making functions. These components jointly establish task-specific operating arrangements, as detailed in Section 5.2.

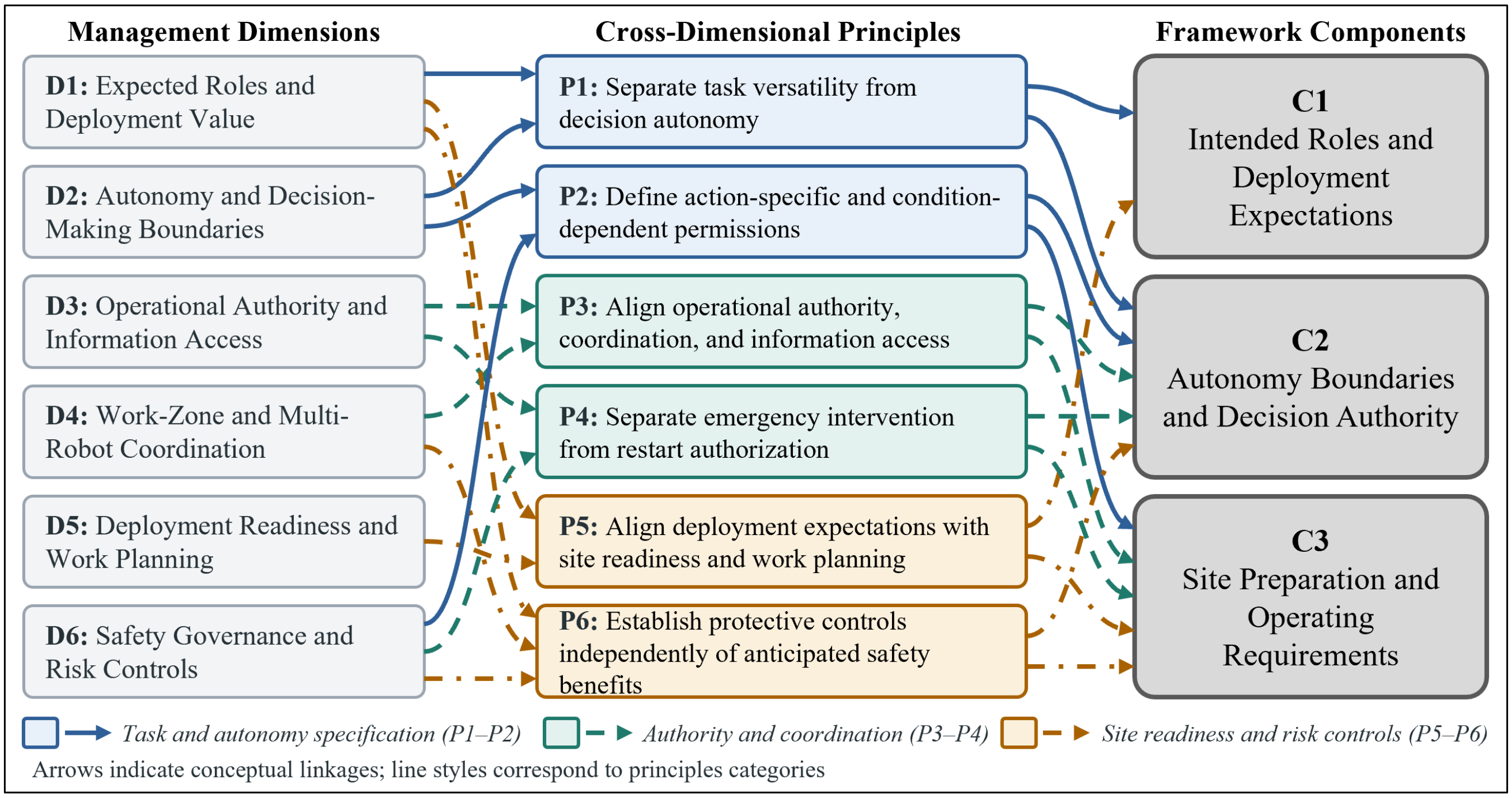

Fig. 5 Cross-dimensional synthesis of practitioner expectations into management principles and framework components

## *5.2 Proposed Conceptual Framework*

The proposed framework integrates the six management principles into three interconnected components: *Intended Roles and Deployment Expectations*, *Autonomy Boundaries and Decision Authority*, and *Site Preparation and Operating Requirements* (Fig. 6). These components are considered jointly rather than sequentially when establishing operating arrangements. The framework distinguishes decision-making and coordination responsibilities from review and supporting input among construction stakeholders.

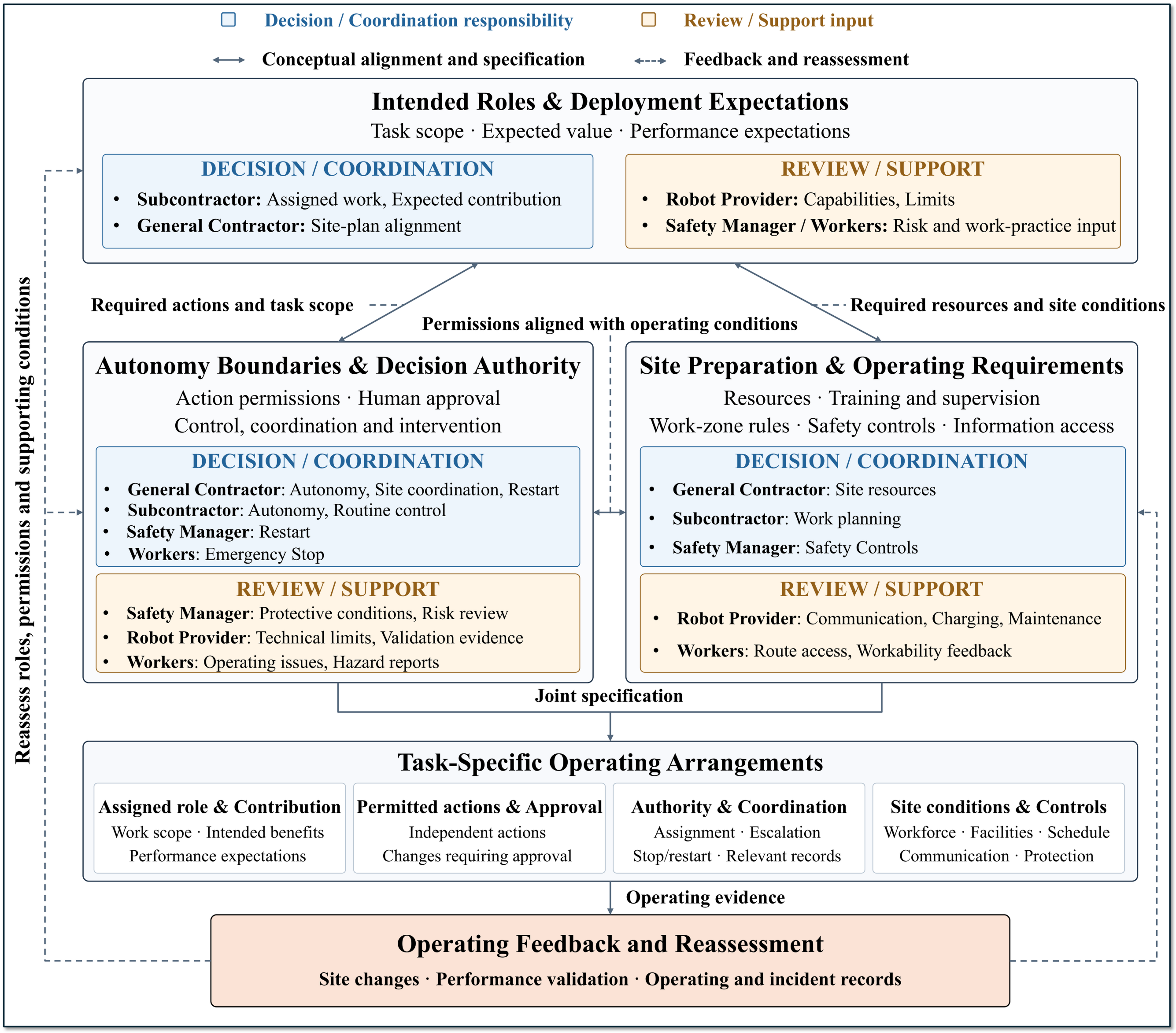

Fig. 6 Proposed conceptual framework for humanoid robot deployment in construction, integrating management requirements and stakeholder responsibilities

The first component, *Intended Roles and Deployment Expectations*, defines assigned work, anticipated contributions, and performance expectations. The operating subcontractor identifies specific tasks and expected contributions, while the general contractor coordinates these assignments with the overall project plan. Robot providers supply information on capabilities and limitations, and safety managers and workers contribute input on risks and existing work practices. The intended work provides a basis for defining corresponding operating permissions and supporting site conditions.

The second component, *Autonomy Boundaries and Decision Authority*, specifies independently permitted actions, approval conditions, and stakeholder authority. The general contractor and operating subcontractor establish autonomy boundaries according to the scope and consequences of operational decisions, supported by safety reviews and technical validation evidence. Routine operating authority is distinguished from site-wide coordination, while emergency-stop permissions are separated from restart authorization. Restarting operations requires approval from designated personnel following an assessment of the cause and operating conditions.

The third component, *Site Preparation and Operating Requirements*, identifies the workforce, infrastructure, work planning, and protective controls necessary to support robotic operations. The general contractor coordinates shared site resources, the operating subcontractor establishes task-specific work plans, and safety managers establish or review protective controls. Robot providers and workers provide technical and operational input. Permitted robotic actions must remain consistent with the supporting conditions and controls available at the site.

The three components jointly inform *Task-Specific Operating Arrangements*, comprising four elements: (1) assigned roles and expected contributions, (2) permitted actions and approval conditions, (3) authority and coordination responsibilities, and (4) supporting site conditions and controls. *Operating Feedback and Reassessment* enables these arrangements to be reconsidered as site conditions, demonstrated capabilities, and operating evidence change.

The proposed stakeholder responsibilities reflect both practitioner preferences and interpretations of stakeholders’ operational functions. Survey findings directly informed selected authority distinctions, whereas other allocations represent conceptual extensions of these findings. The framework therefore supports project-specific decisions consistent with contractual responsibilities, organizational practices, and applicable technical and safety requirements rather than prescribing a uniform authority structure.

### *5.3 Framework Application and Scope*

To illustrate the application of the proposed framework, a hypothetical scenario was developed in which a humanoid robot independently transports boxed construction materials from a designated storage area (Zone S) to an active work area (Zone W), while workers and construction equipment operate in adjacent or shared areas (Fig. 7). The scenario assumes validated material-handling and mobility capabilities, a primary transportation route (R1), and a conditionally approved alternative route (R2). Changes in surrounding activities, temporary obstructions, and work-zone layouts are considered potential sources of operational disruption.

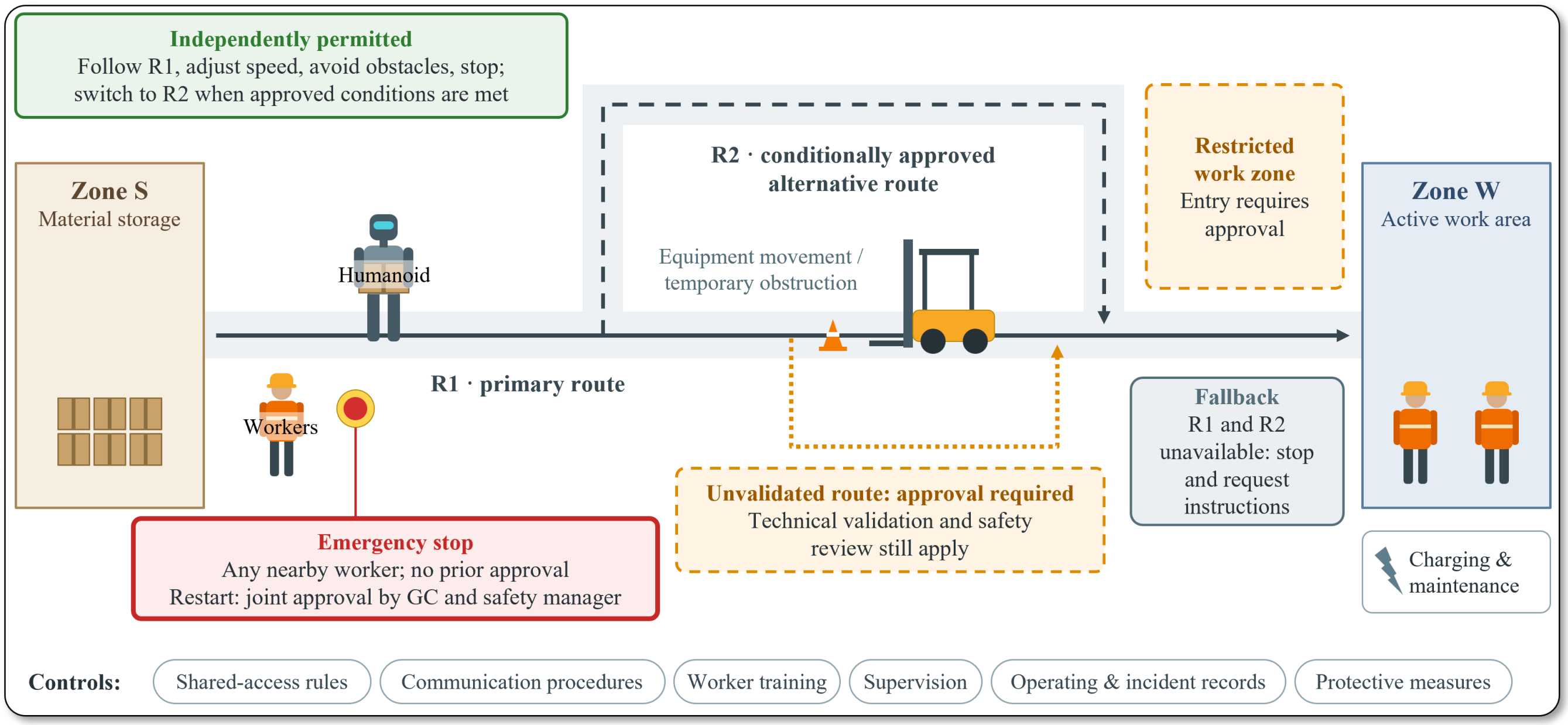

Fig. 7 Hypothetical application scenario for humanoid robot-based material handling and on-site transportation

Applying the framework begins with defining the intended transportation role and its expected contribution to construction operations. The operating subcontractor specifies material types, pickup and delivery locations, delivery frequency, and performance expectations, while the general contractor (GC) coordinates these assignments with other site activities. These decisions establish the scope within which autonomous actions can be permitted. For example, the robot may independently adjust its travel speed, avoid obstacles, or switch to R2 when previously approved operating conditions are satisfied. Entering restricted work zones, using unvalidated routes, or modifying assigned delivery tasks beyond permitted limits requires human authorization.

These permissions are established in conjunction with corresponding site preparation and operating requirements. Independent route modification, for example, is contingent on the availability of validated routes, shared-access rules, communication procedures, and appropriate protective controls. Workforce training and supervision arrangements support the implementation of these permissions. The three framework components therefore jointly determine the task-specific operating arrangements rather than treating task assignment, autonomy authorization, and site preparation as separate decisions. The resulting arrangements and associated stakeholder responsibilities are detailed in Table S6.

During operation, the framework distinguishes adjustments within established permissions from changes requiring managerial intervention or reassessment. If R1 becomes temporarily obstructed, the robot may use R2 provided that its approved operating conditions remain satisfied. If neither route is available, the robot must stop and request instructions rather than independently select an unvalidated route. Repeated obstructions, however, may indicate that the existing transportation arrangements are no longer appropriate, requiring the operating subcontractor and GC to reconsider delivery schedules, route allocation, or shared-access arrangements. This distinction illustrates how changes in operating conditions can require adjustments to both robotic behavior and construction site management.

Safety-related interruptions involve a separate set of decisions. Nearby workers may initiate an emergency stop without prior approval, whereas restarting operations requires verification of the cause of the interruption and the applicable protective conditions. In this scenario, restart authorization is jointly assigned to the GC and safety manager, with technical support from the robot provider where necessary. This allocation illustrates a possible implementation of the distinction between emergency intervention and restart authorization rather than a universally applicable approval procedure.

Operating feedback also provides a basis for reconsidering previously established permissions. Changes in work-zone layouts, recurring operational conflicts, safety-related interruptions, and successful site-specific performance validation can trigger reassessment of assigned tasks, autonomy boundaries, stakeholder responsibilities, and supporting site conditions. Examples of reassessment triggers and corresponding management actions are provided in Table S7.

Although several management principles are applicable to other construction robots, their relevance to humanoid robots arises particularly from the potential to perform diverse activities using the same robotic platform. Reassigning a humanoid robot from material transportation to material positioning, for example, may require different operating permissions, stakeholder approvals, and protective controls despite using the same robot. The framework thus supports the task-specific establishment and reassessment of operating arrangements. The hypothetical scenario illustrates its potential application to deployment planning, while its effectiveness in supporting actual construction operations requires empirical evaluation.

# 6. Discussion

## *6.1 Research Implications*

The findings address the three research questions from complementary perspectives. Regarding RQ1, practitioners primarily anticipated the value of humanoid robots in task versatility, continuous operation, and the execution of physically demanding and repetitive activities. Regarding RQ2, practitioners favored action-specific and condition-dependent autonomy boundaries, differentiated stakeholder authority for routine operations, site-wide coordination, emergency intervention, and restart authorization, and emphasized workforce training, supporting infrastructure, work planning, and protective controls. Regarding RQ3, the proposed conceptual framework integrates these considerations into task-specific operating arrangements that accommodate changes in assigned activities and site conditions. These findings provide a basis for discussing the evolution of construction jobsites and management systems, priorities for humanoid robot development, and the governance of robotic operations within construction projects.

The first implication concerns the evolution of construction jobsites and management systems. Vora et al. (2024) identified the lack of a skilled workforce as a major barrier to construction robot adoption, while Law et al. (2022) identified adoption benefits and barriers and classified stakeholders into five groups based on their shared interests and concerns. The present findings extend these perspectives by showing that preferences for robots capable of adapting to existing construction processes coexist with expectations for changes in workforce preparation, site infrastructure, and work planning. This coexistence distinguishes physical compatibility from organizational and operational compatibility. Human-like configurations offer opportunities to operate within environments originally designed for workers, while introducing additional demands on shared resources, supervision, communication, and scheduling. Jobsite evolution therefore involves incorporating robotic operations into established construction management processes alongside adapting physical site conditions.

The second implication concerns priorities for humanoid robot development. As shown in Fig. 1, practitioners anticipated the comparative value of humanoid robots primarily in task flexibility, while favoring task-specialized robots in terms of productivity, safety and reliability, and cost efficiency. The preference for productivity exceeding that of human workers among more than half of the respondents further suggests that task versatility alone may not justify deployment. Vora et al. (2024) identified reduced rework, monitoring, and quality control as important drivers of construction robot adoption. In the present study, continuous-operation productivity and worker safety were more prominent among the anticipated benefits, while repetitive and physically demanding activities received high suitability ratings. Although differences in survey instruments preclude direct comparison, these patterns suggest that the anticipated value of humanoid robots may be particularly associated with sustained physical task execution across diverse activities. From a management perspective, humanoid robot development should therefore pursue task versatility alongside operational productivity, reliability, environmental adaptability, and safety-related responsiveness. Configurable autonomy represents an additional development consideration, enabling these capabilities to be utilized within task-specific management arrangements.

The distinction between task versatility and decision-making autonomy can be interpreted through the model of human interaction with automation proposed by Parasuraman et al. (2000), which differentiates information acquisition, information analysis, decision and action selection, and action implementation and allows different levels of automation to be assigned to these functions. The present findings complement this theoretical perspective by emphasizing the organizational consequences of autonomous actions in construction. For example, independently responding to a local obstruction and modifying a work sequence that affects another subcontractor involve different managerial implications. Consequently, autonomy authorization involves both the allocation of functions between humans and robots and the distribution of decision authority among construction stakeholders. For general-purpose humanoid robots, reassignment to a different construction activity can require reassessment of autonomous permissions even when the robotic platform remains unchanged.

This organizational perspective also complements existing approaches to construction robot operation planning. Li et al. (2026a) developed a planning schema comprising 56 attributes across four categories: physical properties, operational requirements, safety, and activity. While this schema structures the information needed to assess and plan robotic operations, the proposed framework focuses on establishing corresponding decision authority, autonomous permissions, and approval conditions among construction stakeholders. Connecting planning information with operational authority is particularly important in construction projects involving multiple subcontractors, where decisions made within individual robotic operations can affect other organizations and site-wide activities. Task-specific operating arrangements thus provide a means of linking robot operation planning with organizational coordination and operational accountability.

The exploratory subgroup findings highlight the distinction between shared management priorities and context-dependent operating arrangements. Preferences concerning worker safety and managerial authority over robot autonomy were broadly consistent across respondent groups, whereas preferences regarding managerial approval of robot-initiated changes to workers’ task sequences varied. This variation suggests that common management principles can coexist with different expectations regarding the extent of managerial oversight. The proposed framework accommodates these differences by allowing specific approval conditions and authority arrangements to be established according to project-level organizational practices and operating conditions.

## *6.2 Limitations and Future Research*

Several limitations should be considered when interpreting the findings. First, the survey examined self-reported practitioner expectations under a hypothetical deployment scenario approximately 5–10 years in the future. Respondents generally had limited professional experience with construction robotics, and their expectations may evolve through direct exposure to humanoid robot operations. Second, the modest sample size, nonprobability recruitment approach, and geographical concentration limit the generalizability of the findings. Response locations were identified using IP-derived location data and do not necessarily represent respondents’ nationalities, project locations, or the regulatory environments in which they work. Differences in subgroup composition further limit the interpretation of location-based comparisons.

Third, the respondent-level cross-tabulations examined selected combinations of management preferences descriptively and did not establish statistical associations or causal relationships. The exploratory subgroup analyses also involved limited sample sizes, restricting the ability to distinguish between location-related and professional role-related influences. Finally, although the questionnaire was refined through a two-round expert review, the resulting conceptual framework has not been independently evaluated by experts or empirically validated through field deployment.

Future research should evaluate the framework’s completeness, clarity, and practical applicability through independent expert assessment and subsequent field studies. Larger and more diverse samples, particularly practitioners and workers with direct experience in robotic operations, would support further investigation of management requirements across construction contexts. Empirical evaluations should also examine how alternative autonomy permissions, stakeholder authority arrangements, and site preparation strategies influence safety, productivity, and work coordination.

## 7. Conclusion

This study examined construction practitioners’ expectations and management requirements for future humanoid robot deployment and developed a conceptual framework for their integration into construction operations. Based on six management dimensions identified through a literature review, a structured questionnaire was developed and refined through a two-round expert review. Item-level descriptive analyses, respondent-level cross-tabulations, and exploratory subgroup analyses of 56 valid responses informed the development of six integrated management principles.

The findings indicate that preparing for humanoid robot integration involves organizational and operational changes alongside technological development. Practitioners valued task versatility, environmental adaptability, and safety-related responsiveness while emphasizing workforce preparation, supporting infrastructure, and adjustments to construction planning. Their preferences also highlighted the importance of defining autonomous permissions and allocating decision authority according to the scope and consequences of robotic actions.

The proposed framework integrates these considerations into task-specific operating arrangements and incorporates reassessment as assigned activities, demonstrated capabilities, and site conditions change. Its application was illustrated through a hypothetical material handling and on-site transportation scenario. The principal contribution of this study lies in connecting humanoid robot development with jobsite preparation and operational governance within an integrated construction management perspective. Future research should refine and validate the proposed framework through broader practitioner investigations, independent expert evaluation, and actual construction site deployments.

## Data Availability Statement

Some or all data, models, or code that support the findings of this study are available from the corresponding author upon reasonable request.

## Acknowledgement

The authors would like to express their sincere gratitude to Byungho An of Samsung C&T’s Engineering & Construction (E&C) Group and Lane Wright of the Department of Construction Science at Texas A&M University for their valuable insights and support throughout this research.

## Supplemental Materials

Protocol S1 and Tables S1-S7 are available at https://doi.org/10.5281/zenodo.24957069.